\documentclass[11pt]{article}

\usepackage[preprint]{acl}

\usepackage{times}
\usepackage{latexsym}
\usepackage[T1]{fontenc}
\usepackage[utf8]{inputenc}
\usepackage{microtype}
\usepackage{inconsolata}

\usepackage{amsmath}
\usepackage{amssymb}

\usepackage{graphicx}
\usepackage{booktabs}
\usepackage{multirow}
\usepackage{array}

\usepackage{pdfpages}

\usepackage{verbatim}
\usepackage{url}

\title{
QMemBench: Benchmarking
\mbox{Query-Conditioned} Agent Memory
for Personalized E-Commerce
}

\author{
Jiaxuan Shen, Yupei Yang, Xuefeng Li, Huanhuan Li, Wenxia Li, Lin Yang, Wanxi Deng, Chong Ma, Shikui Tu
}

\begin{document}

\maketitle

\begin{abstract}

Agent memory is essential for personalized e-commerce agents to reuse
user preferences and constraints across interactions. However, existing
benchmarks primarily evaluate downstream responses or task outcomes,
making it difficult to isolate the quality of the memory itself. We
introduce \textbf{QMemBench}, a benchmark for directly evaluating
\emph{query-conditioned agent memory} in personalized e-commerce. Built
from  real-world order histories and queries from a
large-scale instant-retail platform, the benchmark evaluates whether a
memory system serves information that is both historically supported and
relevant to the current query. Each instance is paired with a
query-specific target memory, enabling multi-level evaluation at the
parameter, semantic, slot, and preference-dimension levels. Experiments
across five agent memory systems and reference baselines reveal
substantial differences across systems, evaluation levels, and
preference dimensions. We further validate the benchmark in a real-world
production setting using an independently developed production-side
memory evaluation protocol. Together, these results establish
\textbf{QMemBench} as a direct and practically grounded
evaluation framework for agent memory in personalized e-commerce.

\end{abstract}

\section{Introduction}
\label{sec:introduction}

Personalized e-commerce agents require access to user preferences and
constraints that are often absent from the current request. This
requirement is particularly important in high-frequency retail
settings, where repeated purchases provide longitudinal behavioral
evidence of fine-grained and recurring user preferences. Agent memory
enables such evidence to be consolidated across interactions and
selectively exposed when processing subsequent requests.

Direct evaluation of agent memory presents two fundamental challenges.
First, user preferences are often supported by evidence distributed
across multiple historical interactions rather than by isolated
explicit statements. Second, the utility of memory is conditioned on
the current query. The same interaction history may support multiple
valid preferences, only a subset of which is relevant to a particular
request. Consequently, evaluating agent memory requires jointly
assessing whether served information is supported by historical
evidence and whether it is relevant to the current query.

Existing evaluation paradigms provide limited support for directly
assessing these properties at the memory-serving boundary. Long-term
memory benchmarks primarily evaluate whether historical information can
be used to produce correct downstream responses~\citep{
maharana2024evaluating,
wu2025longmemeval,
jiang2025personamem}.
E-commerce benchmarks and memory-augmented shopping agents similarly
emphasize downstream outcomes, including product selection,
personalized behavior, and task completion~\citep{
wang2026shoppingbench,
ling2026shopperbench,
yu2026shoppingcompanion}.
Such outcomes jointly depend on memory, reasoning, search,
recommendation, and execution, and therefore do not directly isolate
the contribution of the memory system. Downstream success does not
necessarily imply that appropriate historical information was served,
while downstream failure cannot be uniquely attributed to memory.
These limitations motivate direct evaluation at the output boundary of
the memory system.

We introduce \textbf{QMemBench}, a benchmark for
\emph{query-conditioned agent memory serving} in personalized
e-commerce. The benchmark is constructed from real-world order histories
and user queries provided by an industry partner through
an academic--industry collaboration. It contains 8,339 benchmark instances covering
217,744 historical orders, with each instance pairing a real-world
query with its corresponding user history and query-specific target
memory. Given a user history and query, each evaluated agent memory
system constructs its persistent memory using its native mechanism and
subsequently serves query-relevant information. The resulting served
memory is evaluated against a target containing information that is both
supported by historical behavior and relevant to the current query.
This formulation preserves system-specific memory formation, storage,
and retrieval mechanisms while establishing the final served memory as
a common evaluation boundary across heterogeneous systems.

We evaluate memory quality at the parameter, semantic, slot, and
preference-dimension levels. Experiments across five agent memory
systems and two reference baselines reveal substantial variation across
both systems and evaluation levels. In particular, no single evaluated
method consistently dominates across all metrics: Full Context obtains
the highest parameter F1 and weighted slot score, whereas RAG achieves
the highest slot F1. Performance also varies substantially across
preference dimensions, indicating that aggregate scores alone do not
fully characterize memory-serving quality. We further conduct
production-side validation by applying benchmark cases to a production
Agent Memory service under an independently developed evaluation
protocol. The production evaluation achieves a 91.0\% pass rate on the
sampled cases, providing complementary evidence that the benchmark can
be incorporated into a real-world production memory evaluation
pipeline.

Our contributions are summarized as follows:

\begin{itemize}

\item \textbf{Query-conditioned memory evaluation.}
We formulate query-conditioned agent memory as an explicit
evaluation target, enabling memory quality to be assessed independently
of subsequent agent reasoning and task execution.

\item \textbf{A real-world benchmark for personalized e-commerce.}
We construct \textbf{QMemBench} with 8,339 real-world benchmark
instances covering 217,744 historical orders, with query-specific
target memories grounded in historical behavioral evidence.

\item \textbf{Multi-level evaluation of heterogeneous memory systems.}
We develop a unified evaluation protocol spanning parameter, semantic,
slot, and preference-dimension levels, enabling heterogeneous agent
memory systems to be evaluated at a common serving boundary while
preserving their native memory mechanisms.

\item \textbf{Empirical evaluation and production-side validation.}
We systematically evaluate five agent memory systems and two reference
baselines, revealing substantial variation across systems, evaluation
levels, and preference dimensions. Production-side validation further
provides complementary evidence of the benchmark's practical
applicability in real-world memory evaluation.

\end{itemize}

\section{Related Work}
\label{sec:related_work}

\subsection{Agent Memory Benchmarks}

Long-term memory benchmarks evaluate whether LLM-based agents can retain,
retrieve, update, and reason over information across extended interaction
histories, covering capabilities such as multi-session reasoning, temporal
reasoning, knowledge updating, selective forgetting, and long-range
understanding~\citep{
maharana2024evaluating,
wu2025longmemeval,
tan2025membench,
hu2025memoryagentbench}.
Recent benchmarks increasingly consider personalized and evolving user
information, including implicit preferences and long-term behavioral
histories~\citep{
jiang2025personamem,
jiang2025personamemv2,
zhang2026memorycd,
salemi2024lamp}.
Other benchmarks investigate more specific aspects of memory
evaluation. HaluMem examines memory extraction, updating, and
memory-based question answering, while MemCalib evaluates
whether downstream models appropriately use retrieved memory
information~\citep{
chen2025halumem,
cao2026memcalib}.
Evo-Memory further evaluates memory evolution and experience
reuse across sequential task streams~\citep{wei2025evomemory}.
However, existing benchmarks typically evaluate memory through
downstream responses, isolated memory operations, or general
long-term retention, rather than directly assessing whether the
memory served for a specific query is both historically supported
and query relevant. QMemBench focuses explicitly on this
query-conditioned memory-serving boundary.

\subsection{Agent Memory Systems}

Agent memory systems employ diverse mechanisms for constructing,
organizing, maintaining, and retrieving information accumulated
through interactions. Existing approaches range from hierarchical
and persistent memory architectures to structured memory networks,
temporal knowledge graphs, and self-evolving memory mechanisms
~\citep{
park2023generativeagents,
zhong2024memorybank,
MemGPT,
mem0,
A-MEM,
rasmussen2025zep,
langmem2025,
kang2025memoryos}.
Despite their architectural differences, these systems generally involve
multiple stages of memory formation, consolidation, updating, and
query-time retrieval. This distinguishes agent memory from conventional
retrieval-augmented generation~\citep{lewis2020rag}, as the memory itself
must evolve with an agent's interaction history. LangMem similarly
provides practical infrastructure for persistent memory construction,
maintenance, and retrieval. These architectural differences also make
direct comparison difficult, because systems may expose substantially
different internal representations and retrieval interfaces. Our
evaluation therefore standardizes only the final query-conditioned
memory-serving boundary while preserving each system's native memory
mechanism.

\subsection{Shopping and Personalized Agent Benchmarks}

Research on shopping agents has progressed from interactive product
search and purchasing environments toward realistic, multi-step,
and personalized shopping scenarios~\citep{
yao2022webshop,
lyu2025deepshop,
wang2026shoppingbench,
ling2026shopperbench,
kim2026agenticshop,
yu2026shoppingcompanion}.
Recent work increasingly incorporates realistic products, complex
user constraints, personas, and historical preferences, requiring
agents to infer user-specific information and apply it during
subsequent search and decision making. Nevertheless, these settings
generally evaluate the success of the overall shopping agent, where
memory quality is entangled with reasoning, retrieval, recommendation,
and action execution. In contrast, QMemBench isolates memory serving
itself and evaluates whether the information exposed to the downstream
agent is supported by historical behavior and relevant to the
current query.

\section{Query-Conditioned Agent Memory Evaluation}
\label{sec:benchmark}

We study the direct evaluation of agent memory in personalized
e-commerce. Given a user's historical orders and a current query, the
evaluation asks whether an agent memory system serves the user
information required for that query. The evaluation target is therefore
the memory exposed at the system's serving boundary, rather than a
downstream recommendation or task outcome.

\begin{figure*}[t]
    \centering
    \includegraphics[width=\linewidth]{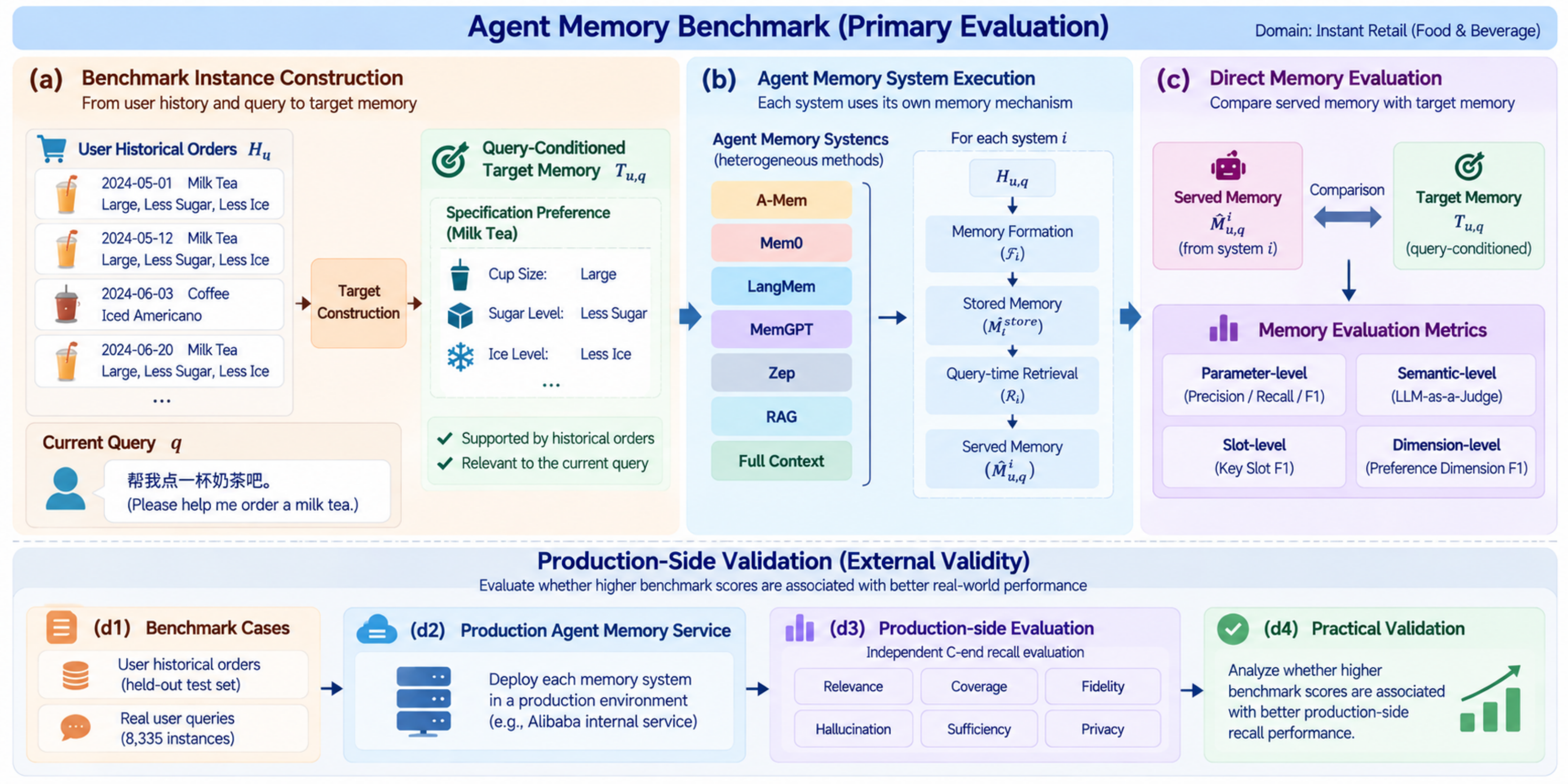}
    \caption{Overview of our query-conditioned agent memory benchmark and
    production-side external validation framework.}
    \label{fig:benchmark_overview}
\end{figure*}

Figure~\ref{fig:benchmark_overview} provides an overview of the benchmark
and its downstream validation framework. The benchmark first constructs
a query-conditioned target memory from historical user behavior, then
executes each memory system using its native memory mechanism, and
directly evaluates the served memory against the target. We further
validate the benchmark against real-world downstream evaluation results.

\subsection{Task Formulation}
\label{sec:task_formulation}

Let $H_u=\{o_1,\ldots,o_n\}$ denote the historical order sequence of
user $u$, and let $q$ denote the current query. An agent memory system
first constructs its own stored memory from $H_u$ and subsequently
retrieves query-relevant information when $q$ arrives:

\begin{equation}
\begin{aligned}
M_u^{\mathrm{store}}
    &= \mathcal{F}(H_u),\\
\hat{M}_{u,q}
    &= \mathcal{R}(M_u^{\mathrm{store}},q).
\end{aligned}
\label{eq:memory_serving}
\end{equation}

where $\mathcal{F}$ and $\mathcal{R}$ denote the system-specific memory
formation and query-time retrieval procedures, respectively.
The resulting $\hat{M}_{u,q}$ is the memory served by the system for
query $q$.

For each pair $(H_u,q)$, the benchmark provides a query-specific target
memory $T_{u,q}$. Direct memory evaluation compares
$\hat{M}_{u,q}$ with $T_{u,q}$. Both memory formation and retrieval may
affect the served memory, but they are not scored separately; the
benchmark evaluates the output of the complete memory system at its
serving boundary.

\subsection{Query-Conditioned Target Memory}
\label{sec:target_memory}

The target $T_{u,q}$ is not an exhaustive representation of the user.
Instead, it contains only information that is supported by the user's
historical behavior and relevant to the current query. Let
$\mathcal{P}(H_u)$ denote the set of preference information supported by
the historical orders. We define

\begin{equation}
    T_{u,q}
    =
    \left\{
    p \in \mathcal{P}(H_u)
    \mid
    p \text{ is relevant to } q
    \right\}.
    \label{eq:target_memory}
\end{equation}

A key distinction from conventional user profiling
is that the target memory is conditioned on the
current information need rather than intended to
represent all persistent user attributes. A complete
user profile may contain many historically valid
preferences that are unnecessary for a particular
query. Treating such information as required memory
would conflate the completeness of user profiling
with the effectiveness of query-time memory serving.
By restricting the target to query-relevant
preferences, QMemBench evaluates whether a memory
system selectively exposes useful historical
information while avoiding unnecessary
personalization.

Target construction therefore imposes two
requirements: historical support and query
relevance. We first extract candidate long-term
preferences from historical orders using a
structured prompting procedure, and then
identify the preferences relevant to the
current query. The historical preference
extraction prompt and historical support
criteria are detailed in
Appendix~\ref{app:preference_extraction_prompt}
and Appendix~\ref{app:historical_support},
respectively. Repeated milk-tea orders support preferences for a large cup,
reduced sugar, and less ice, which are relevant to the current milk-tea
query and therefore included in $T_{u,q}$. The example also illustrates
two serving errors: an incorrect preference value and the inclusion of
historically supported but query-irrelevant information.
The operational rules used to determine historical support and query
relevance are described in Appendix~\ref{app:query_relevance}.

\begin{figure*}[t]
    \centering
    \includegraphics[width=\linewidth]{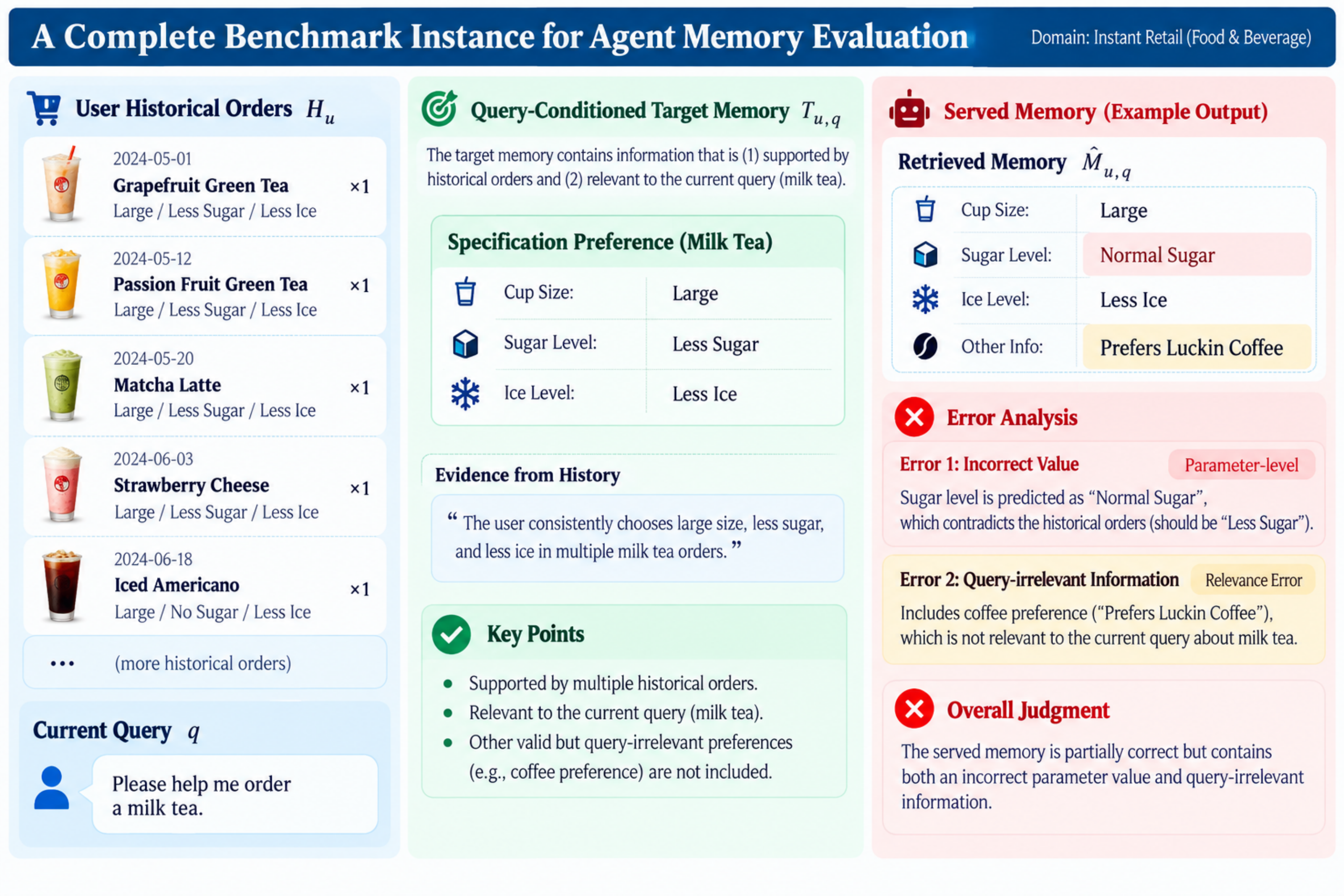}
    \caption{Illustration of a complete benchmark instance and representative
    memory-serving errors.}
    \label{fig:benchmark_instance}
\end{figure*}

\subsection{Unified Memory-Serving Interface}
\label{sec:memory_interface}

Agent memory systems differ substantially in how they form, represent,
store, and retrieve memory. We preserve these native mechanisms and
standardize only the evaluation boundary: each system receives the same
historical evidence and query, and exposes its query-conditioned served
memory $\hat{M}_{u,q}$ for evaluation.

Figure~\ref{fig:benchmark_overview} summarizes the protocol. Each system
constructs its own persistent memory from $H_u$ and applies its native
query-time retrieval procedure to $q$. The resulting
$\hat{M}_{u,q}$ is evaluated against the same query-specific target
$T_{u,q}$ under the protocol introduced in
Appendix~\ref{app:evaluation_metrics}. This interface enables heterogeneous
memory systems to be compared without imposing a shared internal memory
architecture or separately attributing errors to formation, storage, or
retrieval.
\subsection{Evaluation Protocol}
\label{sec:evaluation_protocol}

We evaluate served memory against the query-specific target at multiple
complementary levels. Parameter-level metrics measure the recovery of
fine-grained preference attributes, while raw-output semantic evaluation
captures semantically equivalent information that may differ in surface
form. Slot-level metrics further characterize partial matches and
different types of memory-serving errors. We additionally report results
by preference dimension to expose variation across different types of
user information. Complete metric definitions and the semantic-judge
validation protocol are provided in Appendix~\ref{app:evaluation_metrics} and Appendix~\ref{app:semantic_judge}.

\subsection{Dataset Statistics}
\label{sec:dataset_statistics}

Table~\ref{tab:dataset_statistics} summarizes the benchmark statistics,
and Table~\ref{tab:dimension_distribution} reports the distribution of
target-memory entries across preference dimensions. The distribution is
substantially imbalanced across dimensions, motivating our
dimension-level evaluation in addition to aggregate performance.

The benchmark also includes 93 instances
with empty target memories, where no historically
supported preference is relevant to the current
query. Rather than discarding these cases, we
retain them to evaluate whether memory systems
can appropriately refrain from serving
query-irrelevant or unsupported information.
These instances complement conventional
preference-recovery cases by examining whether
a system can recognize when personalized memory
is unnecessary. Further details are provided in
Appendix~\ref{app:no_relevant_memory}.

\begin{table}[t]
    \centering
    \small
    \begin{tabular}{lr}
        \toprule
        \textbf{Statistic} & \textbf{Value} \\
        \midrule
        \# Users & 8,339 \\
        \# Queries & 8,339 \\
        \# Benchmark instances & 8,339 \\
        \# Historical orders & 217,744 \\
        Avg. history length (\# orders) & 25.0 \\
        Avg. history span (days) & 77.3 \\
        \bottomrule
    \end{tabular}
    \caption{Statistics of the deduplicated benchmark.}
    \label{tab:dataset_statistics}
\end{table}

\begin{table}[t]
    \centering
    \small
    \setlength{\tabcolsep}{3pt}
    \begin{tabular}{lrr}
        \toprule
        \textbf{Dimension} & \textbf{\#} & \textbf{\%} \\
        \midrule
        Specification preference  & 4,507 & 54.05 \\
        Ordering habit            & 1,333 & 15.98 \\
        Brand preference          & 992   & 11.90 \\
        Taste preference          & 964   & 11.56 \\
        Category preference       & 530   & 6.36 \\
        Dietary taboo and allergen & 13   & 0.16 \\
        \midrule
        \textbf{Total} & \textbf{8,339} & \textbf{100.00} \\
        \bottomrule
    \end{tabular}
    \caption{Distribution of target-memory entries across preference dimensions.}
    \label{tab:dimension_distribution}
\end{table}

\section{Experiments}
\label{sec:experiments}

We conduct experiments to answer four research questions:

\begin{itemize}
\item \textbf{RQ1:} How well do existing agent memory systems serve
historically supported and query-relevant user information?

\item \textbf{RQ2:} How does memory-serving performance vary across
different types of user preferences and constraints?

\item \textbf{RQ3:} Are the evaluation results robust to heterogeneous
memory representations and the normalization required for structured
diagnostics?

\item \textbf{RQ4:} Can the proposed benchmark be applied to
evaluating agent memory in a real-world production setting?

\end{itemize}

\subsection{Experimental Setup}
\label{sec:experimental_setup}

We conduct all experiments on the benchmark described in
Section~\ref{sec:task_formulation}, following the query-conditioned memory-serving
protocol defined in Section~\ref{sec:benchmark}.

\paragraph{Evaluated Systems.}
We evaluate five representative agent memory systems: Mem0~\citep{mem0}, LangMem~ \citep{langmem2025},
A-Mem~\citep{A-MEM}, MemGPT~\citep{MemGPT}, and Zep~\citep{rasmussen2025zep}. These systems cover different approaches to
memory formation, representation, and retrieval. Each system receives
the same user histories and queries while retaining its native memory
construction and retrieval mechanisms. Heterogeneous query-time outputs
are exposed through the unified serving interface described in
Section~\ref{sec:memory_interface}. Detailed system-specific adapters are
provided in Appendix~\ref{app:system_adapters}.

\paragraph{Baselines.}
We include two reference baselines. \textbf{RAG}~\citep{lewis2020rag} retrieves
query-relevant evidence from historical user context without applying
an agent-memory-specific formation and update mechanism.
\textbf{Full Context} provides the complete available user history to
the language model and constructs a comprehensive memory representation
from the full history. Given a query, it then selects query-relevant
information from this representation to produce
$\hat{M}_{u,q}^{\mathrm{FC}}$.

\paragraph{Metrics.}
We use the multi-level evaluation protocol defined in
Section~\ref{sec:evaluation_protocol}. Detailed metric definitions are
provided in Appendix~\ref{app:evaluation_metrics}.

\paragraph{Implementation Details.}
All methods are evaluated using the same benchmark instances, target
memories, and evaluator configuration. We use Kimi-K3(\texttt{Kimi-K3\_L20D\_v1.1})~\citep{kimiteam2026kimik3} as the common language model
for all LLM-based components in the experimental pipeline. Detailed language model
configurations, implementation choices, and
hyperparameter settings are provided in
Appendix~\ref{app:implementation_config}.

\subsection{Main Results: Query-Conditioned Memory Serving}
\label{sec}

Table~\ref{tab:main_results} reports the overall performance of all
methods under the query-conditioned memory-serving protocol. Best results are shown in bold and second-best results are underlined. The
reported metrics characterize complementary aspects of memory quality,
including the recovery of query-relevant target information and the
precision of the information exposed by the memory system.
\begin{table*}[t]
    \centering
    \small
    \setlength{\tabcolsep}{3pt}
    \renewcommand{\arraystretch}{1.0}
    \begin{tabular}{lcccccccc}
        \toprule
        \multirow{2}{*}{\textbf{Method}}
        & \multicolumn{3}{c}{\textbf{Parameter-level}}
        & \multicolumn{1}{c}{\textbf{Semantic}}
        & \multicolumn{4}{c}{\textbf{Slot-level}} \\
        \cmidrule(lr){2-4} \cmidrule(lr){5-5} \cmidrule(lr){6-9}
        & \textbf{P.} $\uparrow$
        & \textbf{R.} $\uparrow$
        & \textbf{F1} $\uparrow$
        & \textbf{P.} $\uparrow$
        & \textbf{Weighted} $\uparrow$
        & \textbf{P.} $\uparrow$
        & \textbf{R.} $\uparrow$
        & \textbf{F1} $\uparrow$ \\
        \midrule
        Full Context
        & \underline{0.6418}
        & \underline{0.5789}
        & \textbf{0.6087}
        & \textbf{0.9074}
        & \textbf{0.6512}
        & 0.6449
        & 0.5776
        & \underline{0.6094} \\

        RAG
        & 0.6133
        & 0.5498
        & 0.5798
        & \underline{0.8990}
        & 0.6199
        & \underline{0.6532}
        & \textbf{0.6010}
        & \textbf{0.6206} \\
        \midrule

        Mem0
        & 0.6124
        & \textbf{0.5876}
        & \underline{0.5997}
        & 0.8912
        & \underline{0.6385}
        & 0.6261
        & \underline{0.5928}
        & 0.6089 \\

        LangMem
        & \textbf{0.6591}
        & 0.5058
        & 0.5724
        & 0.8427
        & 0.5742
        & \textbf{0.6595}
        & 0.5171
        & 0.5797 \\

        A-Mem
        & 0.5583
        & 0.5067
        & 0.5313
        & 0.8314
        & 0.5528
        & 0.5672
        & 0.5104
        & 0.5373 \\

        Zep
        & 0.5780
        & 0.4939
        & 0.5327
        & 0.8290
        & 0.6217
        & 0.5805
        & 0.4921
        & 0.5327 \\

        MemGPT
        & 0.5497
        & 0.5412
        & 0.5455
        & 0.8608
        & 0.5863
        & 0.5812
        & 0.5443
        & 0.5581 \\
        \bottomrule
    \end{tabular}
    \caption{Overall performance on query-conditioned memory serving.}
    \label{tab:main_results}
\end{table*}

Performance varies substantially across both methods and evaluation
levels. Full Context obtains the highest parameter F1 (0.6087),
semantic precision (0.9074), and weighted slot score (0.6512), whereas
RAG achieves the highest slot F1 (0.6206). Among dedicated memory
systems, Mem0 achieves a parameter F1 of 0.5997 and a weighted slot
score of 0.6385, approaching the reference baselines on these structured
metrics. Other systems exhibit more asymmetric precision--recall
profiles; for example, LangMem attains the highest parameter precision
(0.6591) but substantially lower parameter recall (0.5058).

The relative performance of the methods is not consistent across
evaluation levels. In particular, semantic precision is generally
higher than parameter- and slot-level scores, indicating that semantic
agreement alone does not fully characterize the recovery of
fine-grained preference attributes. These differences support the use
of complementary evaluation levels rather than a single aggregate
measure of memory quality.

\paragraph{Implications for Agent Memory Design.}
The competitive performance of Full Context and
RAG highlights an important distinction between
constructing persistent memory and serving useful
information at query time. Although specialized
agent memory systems introduce mechanisms for
memory consolidation, organization, and updating,
these mechanisms do not necessarily translate into
better query-conditioned serving performance.
One possible explanation is that memory compression
or selective retention may discard historical
details that become relevant to subsequent queries.
 These findings
suggest that future agent memory designs should
consider not only long-term memory organization
and maintenance, but also the preservation and
accessibility of query-relevant information.

All results are measured at the memory-serving boundary. Consequently,
the reported scores characterize the quality of the final memory
exposed to the downstream agent, without attributing errors to
individual stages of memory formation, storage, or retrieval.

\subsection{Performance across Preference Dimensions}
\label{sec:dimension_results}

Aggregate F1 scores may obscure substantial differences across
preference types. We therefore report dimension-level F1 scores over
the six target-memory dimensions.

\begin{table*}[t]
    \centering
  
    \small
    \setlength{\tabcolsep}{4.5pt}
    \renewcommand{\arraystretch}{1.08}
    \begin{tabular}{lcccccc}
        \toprule
        \textbf{Method}
        & \textbf{Specification}
        & \textbf{Taste}
        & \textbf{Brand}
        & \textbf{Category}
        & \shortstack{\textbf{Ordering}\\\textbf{Habit}}
        & \shortstack{\textbf{Dietary Taboo}\\\textbf{/ Allergen}} \\
        \midrule
        Full Context
        & 0.7168 & 0.4135 & 0.4516 & 0.4362 & 0.3778 & 0.6923 \\
        RAG
        & 0.6471 & 0.3581 & 0.3846 & 0.3726 & 0.3014 & 0.5385 \\
        \midrule
        Mem0
        & 0.6812 & 0.3768 & 0.3077 & 0.4387 & 0.3895 & 0.7692 \\
        LangMem
        & 0.7245 & 0.3478 & 0.4286 & 0.4613 & 0.3548 & 0.6923 \\
        A-Mem
        & 0.6939 & 0.4211 & 0.4737 & 0.4175 & 0.4052 & 0.6154 \\
        Zep
        & 0.6528 & 0.3913 & 0.3636 & 0.3964 & 0.3716 & 0.6154 \\
        MemGPT
        & 0.5823 & 0.4348 & 0.2500 & 0.3519 & 0.3187 & 0.5385 \\
        \bottomrule
    \end{tabular}
    \caption{F1 scores across preference dimensions.}
    \label{tab:dimension_results}
\end{table*}

The results reveal substantial variation across preference dimensions.
Performance is generally stronger on specification preferences than on
behavioral dimensions such as ordering habits. One possible explanation
is that explicit attributes can often be recovered from individual
historical records, whereas behavioral habits may require aggregation
across multiple interactions.

The dimension-level results also reveal different strengths across
systems. LangMem performs strongly on specification and category
preferences, A-Mem is competitive on taste, brand, and ordering habits,
and Mem0 achieves the highest score on dietary taboo and allergen
information. This variation further shows that aggregate scores can
obscure important differences across preference types.

\subsection{Human Validation of Target Memory Quality}

The reliability of the benchmark depends on the quality of the
query-conditioned target memories used as evaluation references.
We therefore conduct a separate human audit of 287 benchmark
instances. For each audited instance, annotators examine the
historical orders, current query, and constructed target memory,
and assess whether the target provides a valid query-conditioned
representation of historically supported user information.

The human audit yields an overall target accuracy of
\textbf{95.12\%}, providing direct empirical evidence of high
target quality on the audited subset. Detailed annotation criteria
and the audit protocol are provided in Appendix~\ref{app:target_validation}.

\subsection{Robustness to Heterogeneous Memory Representations}
\label{sec:normalization_results}

The evaluated systems expose substantially different native memory
representations. Structured evaluation may therefore be affected by the
procedure used to transform heterogeneous served memory into a common
schema. We explicitly examine this potential source of measurement
error.

\paragraph{Format Compliance and Normalization Fidelity.}
Table~\ref{tab:normalization_results} reports format-level diagnostics
and normalization fidelity.

\begin{table*}[t]
    \centering
    
    \small
    \setlength{\tabcolsep}{3.5pt}
    \renewcommand{\arraystretch}{1.08}
    \begin{tabular}{lcccc}
        \toprule
        \textbf{Method}
        & \textbf{Dim. Parse}
        & \textbf{Param. Parse}
        & \textbf{Avg. Params}
        & \textbf{Norm. Fidelity} \\
        \midrule
        Full Context
        & 94.61\% & 90.72\% & 2.63 & 95.31\% \\
        
        RAG
        & 93.94\% & 89.90\% & 2.27 & 96.19\% \\
        \midrule
        
        Mem0
        & 95.83\% & 89.42\% & 2.71 & 93.52\% \\
        
        LangMem
        & 91.36\% & 83.75\% & 2.38 & 92.68\% \\
        
        A-Mem
        & 93.17\% & 86.28\% & 2.56 & 94.21\% \\
        
        Zep
        & 89.74\% & 78.91\% & 2.83 & 89.22\% \\
        
        MemGPT
        & 92.41\% & 81.01\% & 2.42 & 91.34\% \\
        \bottomrule
    \end{tabular}
    \caption{Normalization analysis.}
    \label{tab:normalization_results}
\end{table*}

A shared normalizer reduces system-specific intervention but does not
guarantee identical normalization error rates across heterogeneous
representations. We therefore audit normalization fidelity separately
for each system, examining information loss, unsupported additions, and
semantic distortion. The normalization procedure and fidelity-audit
protocol are detailed in Appendix~\ref{app:normalization}.

\paragraph{Normalization Fidelity vs. Memory-Serving Quality.}
Normalization fidelity and memory-serving quality
measure different properties. A system may serve
useful information in an unstructured format,
while the normalization procedure may omit or
distort part of that information. Conversely,
a faithfully normalized representation does not
necessarily contain information relevant to
the current query. Separately reporting
normalization fidelity therefore helps
distinguish potential measurement artifacts
from deficiencies in the served memory itself.

\subsection{Production-Side Validation}
\label{sec:production_validation}

To examine the practical applicability of the proposed benchmark, we
evaluate 100 sampled cases using a real-world production memory service
under an independently developed production-side protocol. The protocol
is separate from our benchmark evaluation and assesses memory serving
along six dimensions: relevance, coverage, fidelity, hallucination,
sufficiency, and privacy. Implementation-specific parameters are omitted
for confidentiality.

The production-side evaluation shows that most sampled cases satisfy the
production criteria. The system performs particularly strongly in
fidelity, hallucination control, and privacy, while coverage and
sufficiency are the main sources of performance degradation. These
results provide complementary evidence that QMemBench can be applied
under an independent real-world memory evaluation protocol.

\paragraph{Failure Analysis.}
Failures include empty retrieval, insufficient preference coverage,
query-irrelevant retrieval, factual inconsistency, unsupported
information, and privacy violations; categories are not mutually
exclusive. Most failures are associated with missing or insufficiently
retrieved user information, while factual inconsistency, unsupported
information, and privacy-related failures are less prominent. This
suggests that production-side errors arise primarily from insufficient
exposure of relevant user information rather than incorrect or
unsupported content. Detailed evaluation criteria and the confidentiality-preserving production-side protocol are provided in    Appendix~\ref{app:production_validation}.

\section{Conclusion}

Real-world agent memory extends beyond retaining
information from past interactions: a memory system
must identify user preferences and constraints
supported by historical behavior and serve relevant
information for the current query. By grounding
evaluation in real-world e-commerce histories and
query-specific target memories, QMemBench directly
evaluates memory at the serving boundary while
accommodating heterogeneous memory systems.

Our experiments show that memory-serving quality
varies across systems, evaluation levels, and
preference dimensions, highlighting the value of
complementary evaluation criteria rather than a
single aggregate metric. Different memory systems
exhibit distinct strengths and weaknesses across
preference types, which may be obscured by overall
performance alone. We hope QMemBench can provide
a practical and reproducible foundation for
developing and evaluating more reliable,
personalized, and context-aware agent memory systems.

Future work could extend QMemBench to broader
domains and interaction types, incorporate richer
behavioral signals and temporal preference changes,
and develop finer-grained diagnostics to better
understand memory-serving failures.


\section*{Limitations}

QMemBench currently focuses on personalized
e-commerce in an instant-retail setting,
which may limit its generalizability to
other domains. Moreover, the constructed
target memories rely on observable historical
orders and may not fully capture users'
underlying preferences or evolving intentions.

\section*{Ethical Considerations}

QMemBench is developed through an academic--industry
collaboration using real-world e-commerce order histories
and user queries. All experiments use model APIs hosted
on the industry partner's infrastructure.
The dataset is not publicly released due to privacy
concerns, and any future release will require
de-identification and appropriate authorization.
QMemBench is intended solely for evaluating agent
memory systems, rather than unrestricted collection
or disclosure of personal information.



\bibliography{custom}

@inproceedings{lewis2020rag,
  title     = {Retrieval-Augmented Generation for Knowledge-Intensive {NLP} Tasks},
  author    = {Lewis, Patrick and
               Perez, Ethan and
               Piktus, Aleksandra and
               Petroni, Fabio and
               Karpukhin, Vladimir and
               Goyal, Naman and
               K{\"u}ttler, Heinrich and
               Lewis, Mike and
               Yih, Wen-tau and
               Rockt{\"a}schel, Tim and
               Riedel, Sebastian and
               Kiela, Douwe},
  booktitle = {Advances in Neural Information Processing Systems},
  volume    = {33},
  pages     = {9459--9474},
  year      = {2020}
}

@inproceedings{zheng2023judging,
  title     = {Judging {LLM}-as-a-Judge with {MT-Bench} and Chatbot Arena},
  author    = {Zheng, Lianmin and
               Chiang, Wei-Lin and
               Sheng, Ying and
               Zhuang, Siyuan and
               Wu, Zhanghao and
               Zhuang, Yonghao and
               Lin, Zi and
               Li, Zhuohan and
               Li, Dacheng and
               Xing, Eric P. and
               Zhang, Hao and
               Gonzalez, Joseph E. and
               Stoica, Ion},
  booktitle = {Advances in Neural Information Processing Systems},
  volume    = {36},
  year      = {2023},
  doi       = {10.52202/075280-2020}
}

@inproceedings{liu2023geval,
  title     = {{G-Eval}: {NLG} Evaluation using {GPT-4} with Better Human Alignment},
  author    = {Liu, Yang and
               Iter, Dan and
               Xu, Yichong and
               Wang, Shuohang and
               Xu, Ruochen and
               Zhu, Chenguang},
  booktitle = {Proceedings of the 2023 Conference on Empirical Methods in Natural Language Processing},
  pages     = {2511--2522},
  publisher = {Association for Computational Linguistics},
  year      = {2023},
  doi       = {10.18653/v1/2023.emnlp-main.153}
}

@inproceedings{salemi2024lamp,
  title     = {{LaMP}: When Large Language Models Meet Personalization},
  author    = {Salemi, Alireza and
               Mysore, Sheshera and
               Bendersky, Michael and
               Zamani, Hamed},
  booktitle = {Proceedings of the 62nd Annual Meeting of the Association for Computational Linguistics (Volume 1: Long Papers)},
  pages     = {7370--7392},
  publisher = {Association for Computational Linguistics},
  year      = {2024},
  doi       = {10.18653/v1/2024.acl-long.399}
}

@inproceedings{maharana2024evaluating,
  title     = {Evaluating Very Long-Term Conversational Memory of {LLM} Agents},
  author    = {Maharana, Adyasha and
               Lee, Dong-Ho and
               Tulyakov, Sergey and
               Bansal, Mohit and
               Barbieri, Francesco and
               Fang, Yuwei},
  booktitle = {Proceedings of the 62nd Annual Meeting of the Association for Computational Linguistics (Volume 1: Long Papers)},
  pages     = {13851--13870},
  publisher = {Association for Computational Linguistics},
  year      = {2024},
  doi       = {10.18653/v1/2024.acl-long.747}
}

@inproceedings{wu2025longmemeval,
  title     = {{LongMemEval}: Benchmarking Chat Assistants on Long-Term Interactive Memory},
  author    = {Wu, Di and
               Wang, Hongwei and
               Yu, Wenhao and
               Zhang, Yuwei and
               Chang, Kai-Wei and
               Yu, Dong},
  booktitle = {International Conference on Learning Representations},
  year      = {2025}
}

@inproceedings{jiang2025personamem,
  title     = {Know Me, Respond to Me: Benchmarking {LLM}s for Dynamic User Profiling and Personalized Responses at Scale},
  author    = {Jiang, Bowen and
               Hao, Zhuoqun and
               Cho, Young Min and
               Li, Bryan and
               Yuan, Yuan and
               Chen, Sihao and
               Ungar, Lyle and
               Taylor, Camillo J. and
               Roth, Dan},
  booktitle = {Conference on Language Modeling},
  year      = {2025}
}

@article{MemGPT,
  title   = {{MemGPT}: Towards {LLM}s as Operating Systems},
  author  = {Packer, Charles and
             Wooders, Sarah and
             Lin, Kevin and
             Fang, Vivian and
             Patil, Shishir G. and
             Stoica, Ion and
             Gonzalez, Joseph E.},
  journal = {arXiv preprint arXiv:2310.08560},
  year    = {2023},
  doi     = {10.48550/arXiv.2310.08560}
}

@inproceedings{mem0,
  title     = {Mem0: Building Production-Ready AI Agents with Scalable Long-Term Memory},
  author    = {Chhikara, Prateek and
               Khant, Dev and
               Aryan, Saket and
               Singh, Taranjeet and
               Yadav, Deshraj},
  booktitle = {ECAI 2025: 28th European Conference on Artificial Intelligence},
  pages     = {2993--3000},
  publisher = {IOS Press},
  year      = {2025},
  doi       = {10.3233/FAIA251160}
}

@inproceedings{A-MEM,
  title     = {{A-MEM}: Agentic Memory for {LLM} Agents},
  author    = {Xu, Wujiang and
               Liang, Zujie and
               Mei, Kai and
               Gao, Hang and
               Tan, Juntao and
               Zhang, Yongfeng},
  booktitle = {Advances in Neural Information Processing Systems},
  volume    = {38},
  year      = {2025},
  doi       = {10.52202/085713-0593}
}

@article{rasmussen2025zep,
  title   = {Zep: A Temporal Knowledge Graph Architecture for Agent Memory},
  author  = {Rasmussen, Preston and
             Paliychuk, Pavlo and
             Beauvais, Travis and
             Ryan, Jack and
             Chalef, Daniel},
  journal = {arXiv preprint arXiv:2501.13956},
  year    = {2025},
  doi     = {10.48550/arXiv.2501.13956}
}

@inproceedings{wang2026shoppingbench,
  title     = {{ShoppingBench}: A Real-World Intent-Grounded Shopping Benchmark for {LLM}-based Agents},
  author    = {Wang, Jiangyuan and
               Xiao, Kejun and
               Sun, Qi and
               Zhao, Huaipeng and
               Luo, Tao and
               Zhang, Jian Dong and
               Zeng, Xiaoyi},
  booktitle = {Proceedings of the AAAI Conference on Artificial Intelligence},
  volume    = {40},
  pages     = {33521--33529},
  year      = {2026},
  doi       = {10.1609/aaai.v40i39.40640}
}

@inproceedings{ling2026shopperbench,
  title     = {{ShopperBench}: A Benchmark for Personalized Shopping with Persona-Guided Simulation},
  author    = {Ling, Yuan and
               Yuan, Chunqing and
               Dong, Shujing and
               Yang, Yongjian and
               Mocherla, Nataraj and
               Goyal, Ayush},
  booktitle = {Proceedings of the 19th Conference of the European Chapter of the Association for Computational Linguistics (Volume 5: Industry Track)},
  pages     = {837--846},
  publisher = {Association for Computational Linguistics},
  year      = {2026},
  doi       = {10.18653/v1/2026.eacl-industry.62}
}

@article{yu2026shoppingcompanion,
  title   = {Shopping Companion: A Memory-Augmented {LLM} Agent for Real-World E-Commerce Tasks},
  author  = {Yu, Zijian and
             Xiao, Kejun and
             Zhao, Huaipeng and
             Luo, Tao and
             Zeng, Xiaoyi},
  journal = {arXiv preprint arXiv:2603.14864},
  year    = {2026},
  doi     = {10.48550/arXiv.2603.14864}
}

@inproceedings{yao2022webshop,
  title     = {{WebShop}: Towards Scalable Real-World Web Interaction with Grounded Language Agents},
  author    = {Yao, Shunyu and
               Chen, Howard and
               Yang, John and
               Narasimhan, Karthik},
  booktitle = {Advances in Neural Information Processing Systems},
  volume    = {35},
  year      = {2022},
  doi       = {10.52202/068431-1508}
}

@article{lyu2025deepshop,
  title   = {{DeepShop}: A Benchmark for Deep Research Shopping Agents},
  author  = {Lyu, Yougang and
             Zhang, Xiaoyu and
             Yan, Lingyong and
             de Rijke, Maarten and
             Ren, Zhaochun and
             Chen, Xiuying},
  journal = {arXiv preprint arXiv:2506.02839},
  year    = {2025},
  doi     = {10.48550/arXiv.2506.02839}
}

@article{kimiteam2026kimik3,
  title   = {{Kimi K3}: Open Frontier Intelligence},
  author  = {{Kimi Team}},
  journal = {arXiv preprint arXiv:2607.24653},
  year    = {2026},
  doi     = {10.48550/arXiv.2607.24653}
}

@inproceedings{tan2025membench,
  author    = {Haoran Tan and Zeyu Zhang and Chen Ma and Xu Chen and Quanyu Dai and Zhenhua Dong},
  title     = {MemBench: Towards More Comprehensive Evaluation on the Memory of {LLM}-based Agents},
  booktitle = {Findings of the Association for Computational Linguistics: ACL 2025},
  pages     = {19336--19352},
  year      = {2025},
  publisher = {Association for Computational Linguistics},
  doi       = {10.18653/v1/2025.findings-acl.989},
  url       = {https://aclanthology.org/2025.findings-acl.989/}
}

@inproceedings{hu2025memoryagentbench,
  author    = {Hu, Yuanzhe and Wang, Yu and McAuley, Julian},
  title     = {Evaluating Memory in {LLM} Agents via Incremental Multi-Turn Interactions},
  booktitle = {International Conference on Learning Representations},
  year      = {2026},
  url       = {https://openreview.net/forum?id=DT7JyQC3MR}
}

@article{jiang2025personamemv2,
  author       = {Bowen Jiang and Yuan Yuan and Maohao Shen and Zhuoqun Hao and Zhangchen Xu and Zichen Chen and Ziyi Liu and Anvesh Rao Vijjini and Jiashu He and Hanchao Yu and Radha Poovendran and Gregory Wornell and Lyle Ungar and Dan Roth and Sihao Chen and Camillo Jose Taylor},
  title        = {PersonaMem-v2: Towards Personalized Intelligence via Learning Implicit User Personas and Agentic Memory},
  journal      = {CoRR},
  volume       = {abs/2512.06688},
  year         = {2025},
  doi          = {10.48550/arXiv.2512.06688},
  eprinttype   = {arXiv},
  eprint       = {2512.06688},
  url          = {https://arxiv.org/abs/2512.06688}
}

@article{zhang2026memorycd,
  author       = {Weizhi Zhang and Xiaokai Wei and Wei-Chieh Huang and Zheng Hui and Chen Wang and Michelle Gong and Philip S. Yu},
  title        = {MemoryCD: Benchmarking Long-Context User Memory of {LLM} Agents for Lifelong Cross-Domain Personalization},
  journal      = {CoRR},
  volume       = {abs/2603.25973},
  year         = {2026},
  doi          = {10.48550/arXiv.2603.25973},
  eprinttype   = {arXiv},
  eprint       = {2603.25973},
  url          = {https://arxiv.org/abs/2603.25973}
}

@article{chen2025halumem,
  author       = {Ding Chen and Simin Niu and Kehang Li and Peng Liu and Xiangping Zheng and Bo Tang and Xinchi Li and Feiyu Xiong and Zhiyu Li},
  title        = {HaluMem: Evaluating Hallucinations in Memory Systems of Agents},
  journal      = {CoRR},
  volume       = {abs/2511.03506},
  year         = {2025},
  doi          = {10.48550/arXiv.2511.03506},
  eprinttype   = {arXiv},
  eprint       = {2511.03506},
  url          = {https://arxiv.org/abs/2511.03506}
}

@article{cao2026memcalib,
  author       = {Ruike Cao and Fanyu Zhao and Fugen Yao and Liang Dong and Jian Xu and Guanjun Jiang and Yifei Zhao and Han Zhang and Li Xiao},
  title        = {MemCalib: Benchmarking and Optimizing Memory Use in {LLM} Agents},
  journal      = {CoRR},
  volume       = {abs/2609.24259},
  year         = {2026},
  doi          = {10.48550/arXiv.2609.24259},
  eprinttype   = {arXiv},
  eprint       = {2609.24259},
  url          = {https://arxiv.org/abs/2609.24259}
}

@article{wei2025evomemory,
  author       = {Tianxin Wei and Noveen Sachdeva and Benjamin Coleman and Zhankui He and Yuanchen Bei and Xuying Ning and Mengting Ai and Yunzhe Li and Jingrui He and Ed H. Chi and Chi Wang and Shuo Chen and Fernando Pereira and Wang-Cheng Kang and Derek Zhiyuan Cheng},
  title        = {Evo-Memory: Benchmarking {LLM} Agent Test-time Learning with Self-Evolving Memory},
  journal      = {CoRR},
  volume       = {abs/2511.20857},
  year         = {2025},
  doi          = {10.48550/arXiv.2511.20857},
  eprinttype   = {arXiv},
  eprint       = {2511.20857},
  url          = {https://arxiv.org/abs/2511.20857}
}

@inproceedings{park2023generativeagents,
  author    = {Park, Joon Sung and
               O'Brien, Joseph and
               Cai, Carrie Jun and
               Morris, Meredith Ringel and
               Liang, Percy and
               Bernstein, Michael S.},
  title     = {Generative Agents: Interactive Simulacra of Human Behavior},
  booktitle = {Proceedings of the 36th Annual ACM Symposium on User Interface Software and Technology},
  pages     = {1--22},
  year      = {2023},
  publisher = {Association for Computing Machinery},
  doi       = {10.1145/3586183.3606763},
  url       = {https://doi.org/10.1145/3586183.3606763}
}

@inproceedings{zhong2024memorybank,
  author    = {Wanjun Zhong and Lianghong Guo and Qiqi Gao and He Ye and Yanlin Wang},
  title     = {MemoryBank: Enhancing Large Language Models with Long-Term Memory},
  booktitle = {Proceedings of the AAAI Conference on Artificial Intelligence},
  volume    = {38},
  pages     = {19724--19731},
  year      = {2024},
  doi       = {10.1609/aaai.v38i17.29946},
  url       = {https://doi.org/10.1609/aaai.v38i17.29946}
}

@inproceedings{kang2025memoryos,
  author    = {Jiazheng Kang and Mingming Ji and Zhe Zhao and Ting Bai},
  title     = {Memory {OS} of {AI} Agent},
  booktitle = {Proceedings of the 2025 Conference on Empirical Methods in Natural Language Processing},
  pages     = {25961--25970},
  year      = {2025},
  publisher = {Association for Computational Linguistics},
  doi       = {10.18653/v1/2025.emnlp-main.1318},
  url       = {https://aclanthology.org/2025.emnlp-main.1318/}
}

@inproceedings{kim2026agenticshop,
  author    = {Sunghwan Kim and Ryang Heo and Yongsik Seo and Jinyoung Yeo and Dongha Lee},
  title     = {AgenticShop: Benchmarking Agentic Product Curation for Personalized Web Shopping},
  booktitle = {Proceedings of the ACM Web Conference 2026},
  year      = {2026},
  publisher = {Association for Computing Machinery},
  doi       = {10.1145/3774904.3792724},
  url       = {https://doi.org/10.1145/3774904.3792724}
}

@misc{langmem2025,
  author       = {{LangChain Team}},
  title        = {LangMem: Long-Term Memory for Agents},
  year         = {2025},
  howpublished = {Software documentation},
  url          = {https://langchain-ai.github.io/langmem/},
  note         = {Accessed 2026-09-25}
}

\appendix

\appendix

\section{Target Memory Construction Details}
\label{app:target_construction}

This section provides additional implementation details for constructing
the query-conditioned target memory $T_{u,q}$. As described in the main
paper, the target is intended to capture user information that is both
supported by historical behavior and relevant to the current query:
\begin{equation}
T_{u,q}
=
\mathrm{Supported}(H_u)
\cap
\mathrm{Relevant}(q).
\end{equation}

The target memory should therefore not be interpreted as a complete user
profile. A preference may be strongly supported by the user's history
but excluded from $T_{u,q}$ if it is irrelevant to the current query.

\subsection{Preference Taxonomy}
\label{app:preference_taxonomy}

We use a domain-specific preference schema defined prior to target-memory
construction. The schema was provided as part of the domain-specific
annotation specification and contains six dimensions:

\begin{enumerate}
    \item Specification Preference,
    \item Taste Preference,
    \item Allergen and Dietary Taboo,
    \item Brand Preference,
    \item Category Preference
    \item Ordering Habit.
\end{enumerate}

These dimensions provide a common organization for target memories and
structured evaluation. Importantly, the taxonomy was not induced from
the benchmark instances themselves.

\subsection{Historical Support}
\label{app:historical_support}

Candidate preferences are extracted from the historical orders $H_u$.
To avoid treating one-off behaviors as stable preferences, the default
construction procedure requires a candidate preference to occur at
least twice in the observed history:
\begin{equation}
c(p;H_u) \geq k,
\qquad k=2,
\end{equation}
where $c(p;H_u)$ denotes the number of historical observations supporting
preference $p$.

We additionally account for temporal recency using month-level
exponential decay. The most recent month receives weight $1$, and the
weight is halved for each preceding month:
\begin{equation}
w_m = \lambda^m,
\qquad
\lambda=0.5,
\end{equation}
where $m=0$ denotes the most recent month, $m=1$ the preceding month,
and so forth.

\subsection{Historical Preference Extraction Prompt}
\label{app:preference_extraction_prompt}

We use a Chinese-language prompt to extract
long-term user preferences from historical
order records. For readability, we present
an English version of the extraction instructions
below.

\begin{quote}
\small

\textbf{Historical Preference Extraction Instructions}

You are an expert in user preference analysis.
Based on the user's historical order details,
summarize the user's long-term preference memory.

\textbf{Requirements:}

\textbf{1.} Use Simplified Chinese only.
Proper nouns may be retained when necessary.

\textbf{2.} Directly output structured content.
Do not include any opening remarks, prefaces,
introductions, explanations, titles, summaries,
or concluding statements.
The first character must be the Chinese
left lenticular bracket (U+3010).
Do not include introductory sentences such as
"Based on the provided historical order details,
the preferences are summarized as follows."

\textbf{3.} The output must follow the structured
format below. Summarize preferences separately
under each dimension. Dimensions without
relevant information may be omitted.

\medskip
\textbf{[Specification Preferences]}

- Type: Milk tea, Preferences:
[Large cup], [No ice]

- Type: Fruit tea, Preferences:
[Medium cup], [Less ice]

- Type: Coffee, Preferences:
[Hot], [Americano]

\medskip
\textbf{[Taste Preferences]}

- Type: Noodles, Preferences:
[Very spicy]

- Type: Rice dishes / Simple meals,
Preferences: [Light flavor]

\medskip
\textbf{[Allergens]}

- Milk allergy, peanut allergy

\medskip
\textbf{[Dietary Restrictions]}

- No cilantro, no organ meats

\medskip
\textbf{[Brand Preferences]}

- HEYTEA, Starbucks

\medskip
\textbf{[Category Preferences]}

- Milk tea, barbecue, light meals

\medskip
\textbf{[Ordering Habits]}

- Preference for lunchtime orders,
frequent orders of group meal sets

\medskip
\textbf{4.} Within each dimension, list
preferences separately by product category
or type. Preferences belonging to different
categories must be presented as independent
entries rather than merged.

\textbf{5.} Strictly prohibit merging different
product types into a single entry.
For example, milk tea and fruit tea must
be listed separately; noodles and rice
dishes must be listed separately; bullfrog
and fish must be listed separately.
Combined expressions such as
"milk tea / fruit tea" are prohibited.

\textbf{6.} When describing specific
parameters such as product specifications,
flavor, temperature, sweetness, toppings,
and portion size, enclose the corresponding
values in square brackets.
Examples include [Large cup], [No ice],
[Warm], [Very spicy], [Slightly sweet],
[Extra tapioca pearls], [Half sugar],
and [Less ice].

\textbf{7.} For dimensions such as
specification preferences and taste
preferences, where a single product type
may correspond to multiple observed values,
summarize the user's most common preference.
Do not list all observed values together.

For example, if the user usually orders
large cups but occasionally orders medium
cups, output [Large cup].
If the user usually selects very spicy food
but occasionally selects medium spicy food,
output [Very spicy].

Do not output ambiguous combinations such
as [Large cup], [Medium cup] or
[Very spicy], [Medium spicy].

\textbf{8.} Only summarize preferences
supported by the historical orders.
Do not speculate or infer preferences
without sufficient evidence.

\textbf{9.} If a dimension is not
reflected in the historical orders,
omit that dimension entirely.
Do not output "None" or "Unknown".

\end{quote}


\subsection{Query Relevance}
\label{app:query_relevance}

Historical support alone does not determine the
target memory. We first apply a preliminary
query--history relevance filter to determine
whether the current query is associated with
the user's historical orders. This filter
produces a binary YES/NO decision and serves
only as an initial screening step.

For queries passing this filter, historically
supported candidate preferences are further
selected according to their relevance to the
current query. Unlike the preliminary filter,
this selection step identifies the specific
preference information required for the query.
Formally,
\begin{equation}
\begin{aligned}
T_{u,q} = \{p \in P(H_u) \mid\;&
\operatorname{Support}(p,H_u)=1\\
&\land \operatorname{Relevant}(p,q)=1\}.
\end{aligned}
\end{equation}
where $P(H_u)$ denotes the set of candidate
preferences extracted from historical orders.
The preliminary filter determines query--history
association, whereas the subsequent selection
step determines which historically supported
preferences are included in the final target
memory.

\paragraph{Preliminary Query--History Filtering Prompt.}

The following prompt is used for the initial
binary relevance screening rather than the
final target-memory selection. The original
prompt was written in Chinese and used in
our experiments. We provide an English
translation for readability.

\begin{quote}
\small

Determine whether the following user query
has any association with the user's
historical order details.

\textbf{Definition of Association:}

A query is considered related to the
historical orders if at least one of
the following conditions is satisfied:

\textbf{1.} The product, product category,
or brand mentioned in the query has a
corresponding record in the order details.

\textbf{2.} Keywords in the query, such as
store names, product names, or category
names, appear in the order details.

\medskip
\textbf{The following cases must be
classified as NO:}

- The core entity mentioned in the query
does not appear anywhere in the order details.

- The query and historical orders belong
only to the same broad product category.
For example, a query about ``milk tea''
must not be considered related if the
historical orders contain only ``coffee''.

- The association is based only on
speculation about the user's possible
interests, without supporting evidence
in the historical orders.

\medskip
\textbf{User Order Details:}

\texttt{\{user\_order\_detail\}}

\medskip
\textbf{User Query:}

\texttt{\{query\}}

\medskip
If any association exists, respond with
\texttt{YES}; otherwise, respond with
\texttt{NO}.

Do not output any text, explanations,
or punctuation other than
\texttt{YES} or \texttt{NO}.

\end{quote}


\subsection{No-Relevant-Memory Cases}
\label{app:no_relevant_memory}

Not every query requires a personalized memory. If no historically
supported preference or constraint is relevant to the current query, the
instance is retained with an empty target rather than being removed from
the benchmark.

The final dataset contains 93 such instances. These cases provide a
natural test of whether a memory system can avoid serving irrelevant or
unsupported personalization information.

\subsection{Human Quality Audit}

To assess the quality of the automatically constructed targets,
we manually inspect a subset of 287 target-memory instances.
The audit considers three aspects:

\begin{enumerate}
    \item \textbf{Historical Support}: whether the target content is
    supported by the user's observed history and does not contradict
    the observed behavior;

    \item \textbf{Query Relevance}: whether the selected information is
    relevant to the current query and excludes historically supported
    but query-irrelevant information; and

    \item \textbf{Completeness}: whether the target memory includes the
    historically supported information necessary for the current query.
\end{enumerate}

The audit is used as a target-quality assessment rather than an
inter-annotator agreement study.

\section{Unified Memory-System Adapters}
\label{app:system_adapters}

Agent memory systems expose substantially different native
representations. Depending on the system, retrieved memory may appear as
natural-language facts, structured memory records, linked notes,
hierarchical memory objects, or graph-based representations.

We preserve these system-specific mechanisms and standardize only the
query-time serving boundary. For each evaluated system $\mathcal{S}_i$,
we define a deterministic adapter
\begin{equation}
\mathcal{A}_i:
O_{u,q}^{(i)}
\rightarrow
R_{u,q}^{\mathrm{raw},(i)},
\end{equation}
where $O_{u,q}^{(i)}$ is the native query-time output of system
$\mathcal{S}_i$ and $R_{u,q}^{\mathrm{raw},(i)}$ is the raw memory
content exposed to the evaluator.

The adapter is system-specific because different systems expose
different APIs and data structures. However, its operations are
restricted to deterministic field extraction and serialization. The
adapter does not summarize, paraphrase, infer, or semantically rewrite
the retrieved memory.

Thus, the complete evaluation pipeline for system $\mathcal{S}_i$ is
\begin{equation}
H_u
\xrightarrow{\mathcal{F}_i}
M_{u,i}^{\mathrm{store}}
\xrightarrow[\;q\;]{\mathcal{R}_i}
O_{u,q}^{(i)}
\xrightarrow{\mathcal{A}_i}
R_{u,q}^{\mathrm{raw},(i)}.
\end{equation}

This design standardizes what is exposed to the evaluator without
forcing heterogeneous memory systems into a common internal
representation.

\subsection{System-Specific Adapters}
\label{app:system_specific_adapters}

We evaluate multiple representative agent memory systems, including
Mem0, LangMem, A-Mem, MemGPT, and Zep. For each system, the adapter
extracts the content returned by its native query-time retrieval
interface and serializes it into a sequence of raw memory fragments.

\paragraph{Mem0.}
The adapter extracts the memory content returned by Mem0's native
retrieval interface while preserving the textual content of each
retrieved memory item.

\paragraph{LangMem.}
The adapter extracts the memory records returned by the LangMem
retrieval procedure and serializes their content without semantic
rewriting.

\paragraph{A-Mem.}
A-Mem may represent memories as structured and interconnected memory
notes. The adapter preserves the textual content of the retrieved notes
while exposing relevant returned fields in a deterministic serialized
form.

\paragraph{MemGPT.}
The adapter extracts memory content exposed by MemGPT at query time and
serializes the returned memory objects into raw fragments.

\paragraph{Zep.}
For Zep, retrieved memory may contain structured or graph-associated
information. The adapter deterministically exposes the memory content
returned by the native retrieval interface without converting its
semantics into the benchmark schema.

\subsection{Implementation and Package Configurations}
\label{app:implementation_config}

We report the software packages, implementation
choices, and key parameter settings used in our
experiments.

\paragraph{Language Model Configuration.}
We use Kimi-K3
(\texttt{Kimi-K3\_L20D\_v1.1})
as the common language model for LLM-based
components. The model is accessed through
an OpenAI-compatible API hosted by our
industry partner. For direct API calls,
no explicit temperature, top-$p$, or maximum
output token limit is specified; these
parameters follow the endpoint defaults.

We use \texttt{qwen3.7-text-embedding-flash}
with 1024-dimensional embeddings for
components requiring vector representations.

\paragraph{Hyperparameter Configuration.}
The key implementation parameters are summarized
in Table~\ref{tab:implementation_config}.
The configurations are fixed across benchmark
instances and are not adjusted separately
for individual queries.

\begin{table*}[t]
    \centering
    \small
    \begin{tabular}{p{1.5cm}p{3.7cm}p{9.5cm}}
        \toprule
        \textbf{System} &
        \textbf{Implementation / Package} &
        \textbf{Key Configuration} \\
        \midrule

        Mem0 &
        mem0ai v2.0.18 &
        Chroma vector store;
        memory collection: \texttt{user\_memories};
        \texttt{MEM0\_INFER=false}. \\

        LangMem &
        langmem v0.0.30;
        langchain-openai v1.5.1 &
        Memory schemas: \texttt{UserPreference}
        and \texttt{UserEpisode};
        insertion enabled;
        update and deletion disabled. \\

        A-Mem &
        agentic-memory v0.0.1
         &
      
        retrieval top-$k$: 5;
        evolution threshold: 100;
        custom embedding and decoding adaptations
        required for the shared model configuration. \\

        MemGPT &
        Letta SDK
         &
       
        core memory blocks: \texttt{human} and
        \texttt{persona};
        block limit: 2000;
        built-in archival and conversation
        search tools. \\

        Zep &
        graphiti-core
       &
        
        temporal knowledge graph;
        episodic memory ingestion;
        configurable graph retrieval;
        Neo4j-compatible graph backend. \\

        RAG &
        Custom implementation;
        ChromaDB v1.5.9 &
        Chunk size: 400;
        chunk overlap: 50;
        retrieval top-$k$: 5;
        maximum reformatted fragment length:
        8000 characters. \\

        \bottomrule
    \end{tabular}

    \caption{Software packages and key configuration
    interfaces of the evaluated memory systems
    and the RAG baseline. }
    \label{tab:implementation_config}
\end{table*}

The implementations additionally use
\texttt{pandas} (v3.0.5) for data processing
and \texttt{requests} (v2.34.2) for API
communication. LangMem uses
\texttt{pydantic} (v2.13.4) for structured
memory schemas. The embedding configuration
uses \texttt{qwen3.7-text-embedding-flash}
with 1024 dimensions where applicable.

The reported configurations are fixed across
evaluation instances and are not tuned separately
for individual queries.

\section{Structured Memory Normalization}
\label{app:normalization}

Raw served memory is sufficient for semantic evaluation but does not
always provide a directly comparable structure for parameter- and
slot-level metrics. We therefore use two complementary evaluation paths:
\begin{equation}
\begin{aligned}
R_{u,q}^{\mathrm{raw}}
&\rightarrow \text{Semantic Evaluation},\\
R_{u,q}^{\mathrm{raw}}
&\xrightarrow{\mathcal{N}}
R_{u,q}^{\mathrm{structured}}
\rightarrow \text{Structured Evaluation}.
\end{aligned}
\end{equation}

The first path directly compares raw served memory against $T_{u,q}$
and does not require semantic normalization.

The second path applies a shared normalizer $\mathcal{N}$ to obtain a
common structured representation:
\begin{equation}
R_{u,q}^{\mathrm{structured}}
=
\mathcal{N}(R_{u,q}^{\mathrm{raw}}).
\end{equation}
This structured representation is used for parameter- and
slot-level evaluation.

The same normalizer, prompt, model, and decoding configuration are used
for all evaluated memory systems. The normalizer is system-blind: it
receives the served memory content but is not informed which memory
system produced it.

The normalized representation is used only for metrics requiring
explicit structured alignment, including parameter- and slot-level
diagnostics. It is not required by the raw-output semantic evaluation.

\subsection{Limitations of Shared Normalization}
\label{app:normalization_limitations}

Using the same normalizer across systems prevents system-specific
prompt engineering or manually tailored semantic transformations.
However, it does not guarantee identical normalization error rates
across heterogeneous representations. In particular,
\begin{equation}
P(E_{\mathcal{N}}\mid\mathcal{S}_i)
\neq
P(E_{\mathcal{N}}\mid\mathcal{S}_j)
\end{equation}
may hold for two systems $\mathcal{S}_i$ and $\mathcal{S}_j$.

We therefore treat normalization as an auxiliary measurement component
rather than assuming it to be error-free. To quantify potential errors
introduced by this component, we conduct a normalization fidelity audit
and report format-compliance statistics.

\subsection{Normalization Fidelity Audit}
\label{app:normalization_fidelity}

We manually compare raw served memory
$R_{u,q}^{\mathrm{raw}}$ with its normalized representation
$R_{u,q}^{\mathrm{structured}}$. Each normalization result is inspected
for the following outcomes:

\begin{itemize}
    \item \textbf{Faithful}: the normalized representation preserves the
    relevant information in the raw memory;
    \item \textbf{Information Loss}: information present in the raw
    memory is omitted;
    \item \textbf{Unsupported Addition}: the normalized representation
    introduces information absent from the raw memory; and
    \item \textbf{Semantic Distortion}: the meaning of the raw memory is
    altered during normalization.
\end{itemize}

We define normalization fidelity as the proportion of audited
normalizations that are judged faithful:
\begin{equation}
\mathrm{NormFidelity}
=
\frac{
N_{\mathrm{faithful}}
}{
N_{\mathrm{audited}}
}.
\end{equation}

We report normalization fidelity separately for each memory system
rather than assuming a uniform normalization error rate. This analysis
evaluates the reliability of the normalization procedure itself rather
than the quality of the underlying memory system.

\begin{table*}[t]
    \centering
   
    \small
    \begin{tabular}{lcccc}
        \toprule
        \textbf{Method}
        & \textbf{Faithful} $\uparrow$
        & \textbf{Loss} $\downarrow$
        & \textbf{Addition} $\downarrow$
        & \textbf{Distortion} $\downarrow$ \\
        \midrule
        Full Context
        & 95.31\% & 2.27\% & 0.89\% & 1.53\% \\
        RAG
        & 96.19\% & 1.86\% & 0.72\% & 1.23\% \\
        \midrule
        Mem0
        & 93.52\% & 3.14\% & 1.21\% & 2.13\% \\
        LangMem
        & 92.68\% & 3.62\% & 1.37\% & 2.33\% \\
        A-Mem
        & 94.21\% & 2.81\% & 1.06\% & 1.92\% \\
        Zep
        & 89.22\% & 5.17\% & 2.08\% & 3.53\% \\
        MemGPT
        & 91.34\% & 4.19\% & 1.63\% & 2.84\% \\
        \bottomrule
    \end{tabular}
     \caption{Normalization fidelity.}
    \label{tab:normalization_fidelity}
\end{table*}

\subsection{Format Compliance}
\label{app:normalization_format}

We additionally report whether normalized outputs can be reliably
processed by the structured evaluator. The diagnostics include the
dimension parsing rate, parameter parsing rate, and average number of
extracted parameters.

Dimension parsing rate measures the proportion of outputs for which a
valid preference dimension can be identified, while parameter parsing
rate measures the proportion for which at least one valid preference
parameter can be extracted. The average number of extracted parameters
provides an additional diagnostic of the structured representation.

These statistics are complementary to normalization fidelity. Format
compliance measures whether the normalized output can be successfully
parsed, whereas normalization fidelity measures whether the parsed
representation faithfully preserves the meaning of the raw served
memory.

\section{Target Memory Human Validation}
\label{app:target_validation}

We conduct a human audit to assess the quality of the
query-conditioned target memories used as evaluation references.
The audit contains 287 benchmark instances sampled from the
constructed benchmark.

\subsection{Annotation Protocol}

For each audited instance, annotators are provided with the
historical order sequence $H_u$, the current query $q$, and the
constructed target memory $T_{u,q}$. Annotators determine whether
$T_{u,q}$ constitutes a valid query-conditioned representation of
the user information supported by the historical evidence.

A target memory is considered valid only when it satisfies all of
the following criteria:

\begin{itemize}
    \item \textbf{Historical support.}
    The information included in the target memory is supported by
    the user's historical orders and does not contradict the
    observed behavior.

    \item \textbf{Query relevance.}
    The included information is relevant to the current query.
    Historically supported but query-irrelevant information should
    not be included.

    \item \textbf{Completeness.}
    The target memory does not omit historically supported
    information that is necessary for the current query.
\end{itemize}

An instance is marked as correct only when the constructed target
memory satisfies all three criteria. This produces a binary human
judgment
\[
y_i \in \{0,1\}
\]
for each audited instance.

\subsection{Aggregation}

We report the overall target accuracy over the audited subset as

\begin{equation}
\begin{aligned}
\mathrm{TargetAcc}
&= \frac{1}{N_{\mathrm{audit}}}
   \sum_{i=1}^{N_{\mathrm{audit}}} y_i,\\
N_{\mathrm{audit}}
&= 287.
\end{aligned}
\end{equation}

The resulting target accuracy is \textbf{95.12\%}. This result
indicates that the constructed query-conditioned target memories
are highly consistent with the human validation criteria on the
audited subset. Importantly, this audit evaluates the quality of
the benchmark's evaluation references rather than the performance
of any evaluated memory system.
\section{Evaluation Metric Details}
\label{app:evaluation_metrics}

We evaluate served memory at multiple complementary levels because no
single metric fully characterizes memory quality. Specifically, we
consider parameter-level correctness, semantic consistency, slot-level
matching, and performance across preference dimensions.

\subsection{Parameter-Level Evaluation}

Parameter-level evaluation measures whether fine-grained preference
parameters in the target memory are correctly recovered by the served
memory~\citep{zheng2023judging} .

Let $P_T$ denote the set of target parameters and $P_R$ the parameters
extracted from the served memory. We compute micro-averaged precision,
recall, and F1:
\begin{equation}
\mathrm{Precision}_{\mathrm{param}}
=
\frac{|P_R \cap P_T|}{|P_R|},
\end{equation}
\begin{equation}
\mathrm{Recall}_{\mathrm{param}}
=
\frac{|P_R \cap P_T|}{|P_T|},
\end{equation}
and
\begin{equation}
\mathrm{F1}_{\mathrm{param}}
=
\frac{
2\,\mathrm{Precision}_{\mathrm{param}}
\,\mathrm{Recall}_{\mathrm{param}}
}{
\mathrm{Precision}_{\mathrm{param}}
+
\mathrm{Recall}_{\mathrm{param}}
}.
\end{equation}

Parameter precision measures how much of the information returned by
the system is supported by the target memory, and therefore penalizes
unsupported preference parameters. Parameter recall measures how much
of the target information required for the query is successfully
recovered. Parameter F1 summarizes the trade-off between these two
properties.

Parameter-level evaluation is intentionally strict and focuses on
fine-grained preference attributes. It may therefore underestimate
quality when the served and target memories express the same preference
using different surface forms.

\subsection{Semantic Evaluation}

Exact or structured matching may underestimate memory quality when two
memory expressions convey the same user preference using different
surface forms. We therefore complement parameter-level evaluation with
an LLM-based semantic evaluator operating directly on the raw served
memory and target memory.

Semantic precision measures the extent to which information contained
in the served memory is semantically supported by the target memory.
It penalizes unsupported, irrelevant, or semantically inconsistent
information while allowing different expressions of the same underlying
preference.

Semantic recall measures whether the information required by the target
memory is semantically recovered by the served memory. Semantic F1
summarizes the balance between semantic precision and recall.

In the main results, we report semantic precision as a compact indicator
of whether the information exposed at the memory-serving boundary is
supported by the target. Complete semantic evaluation results are
provided in the appendix.

The semantic evaluator operates directly on the raw served memory and
does not require the structured normalization used for parameter- and
slot-level diagnostics.


\subsection{Slot-Level Evaluation}

Parameter-level matching treats preference parameters primarily as
discrete units. To capture finer differences in the degree and type of
semantic correspondence, we additionally perform slot-level evaluation.

For each target and served-memory slot, the evaluator assigns one of
the following relations:

\begin{itemize}
    \item \textbf{Exact}: the served slot exactly matches the target;
    \item \textbf{Equivalent}: the two slots express the same preference
    with different surface forms;
    \item \textbf{Near}: the served slot is semantically close to the
    target but differs in specificity or value;
    \item \textbf{Far}: the served slot is related to the target but
    exhibits a substantial semantic mismatch;
    \item \textbf{Missing}: a target slot is not recovered by the served
    memory;
    \item \textbf{Unsupported}: the served memory introduces a slot that
    is not supported by the target; and
    \item \textbf{Contradiction}: the served slot conflicts with the
    target memory.
\end{itemize}

These relations are aggregated into slot-level precision, recall, F1,
and a weighted score.

Slot precision measures the proportion of served slots that are
supported by the target, while slot recall measures the proportion of
target slots successfully recovered by the served memory. Slot F1
summarizes the balance between slot precision and recall.

The weighted score further distinguishes different degrees of
correspondence. Rather than treating all non-exact matches as equally
incorrect, it assigns relation-specific weights to reflect the severity
of the mismatch. Let $r_i$ denote the relation assigned to the $i$-th
evaluated slot and $w(r_i)$ its corresponding weight. The weighted score
is computed as

\begin{equation}
\mathrm{Score}_{\mathrm{slot}}
=
\frac{1}{N}
\sum_{i=1}^{N} w(r_i),
\end{equation}

where $N$ is the number of evaluated slots.

Exact and semantically equivalent relations receive higher credit,
whereas partial mismatches and errors such as missing, unsupported, or
contradictory information receive lower credit.


\subsection{Preference-Dimension Evaluation}

We additionally report performance separately across the six
preference dimensions used in the benchmark:

\begin{itemize}
    \item specification preference,
    \item taste preference,
    \item brand preference,
    \item category preference,
    \item ordering habit, and
    \item dietary taboo and allergen.
\end{itemize}

Dimension-level evaluation reveals whether memory-serving performance
varies across different types of user information. For example,
explicit product specifications and behavioral ordering habits may
place different demands on memory formation and retrieval.

The benchmark is not uniformly distributed across these dimensions.
In particular, dietary-taboo-and-allergen instances are substantially
sparser than the other dimensions. Dimension-level results should
therefore be interpreted together with the corresponding support counts,
and we avoid drawing strong comparative conclusions from extremely
sparse dimensions alone.
\section{LLM-Judge Validation}
\label{app:judge_validation}

Our semantic evaluation uses an LLM-based judge to compare raw served
memory against query-conditioned target memory. Unlike parameter- and
slot-level evaluation, semantic evaluation operates directly on the raw
served memory and therefore does not depend on the structured
normalization procedure described in Appendix~\ref{app:normalization}.
Because an automatic judge may introduce evaluation bias, we separately
validate the reliability of the semantic evaluator against human
judgments~\citep{liu2023geval}.

\subsection{Semantic Judge}
\label{app:semantic_judge}

For each benchmark instance, the semantic judge receives the current
query $q$, the query-conditioned target memory $T_{u,q}$, and the raw
served memory $R_{u,q}^{\mathrm{raw}}$ produced by the evaluated memory
system. The judge evaluates the served memory along two complementary
dimensions:

\begin{itemize}
    \item \textbf{Semantic Precision}: whether the information contained
    in the served memory is supported by the target memory. Unsupported,
    contradictory, or query-irrelevant information lowers the semantic
    precision score.

    \item \textbf{Semantic Recall}: whether the information required by
    the target memory is recovered by the served memory. Semantically
    equivalent expressions are considered correct even when their
    surface forms differ.
\end{itemize}

For instance $i$, the judge produces continuous semantic precision and
recall scores in the interval $[0,1]$:

\begin{equation}
P_{\mathrm{sem}}^{(i)} \in [0,1],
\qquad
R_{\mathrm{sem}}^{(i)} \in [0,1].
\end{equation}

The instance-level semantic F1 score is computed as

\begin{equation}
F_{1,\mathrm{sem}}^{(i)}
=
\frac{
2P_{\mathrm{sem}}^{(i)}R_{\mathrm{sem}}^{(i)}
}{
P_{\mathrm{sem}}^{(i)}+R_{\mathrm{sem}}^{(i)}
},
\end{equation}

with $F_{1,\mathrm{sem}}^{(i)}=0$ when both precision and recall are
zero.

Dataset-level semantic precision, recall, and F1 are computed using
macro averaging over the $N$ benchmark instances:

\begin{equation}
\begin{aligned}
P_{\mathrm{sem}}
&= \frac{1}{N}
   \sum_{i=1}^{N} P_{\mathrm{sem}}^{(i)},\\
R_{\mathrm{sem}}
&= \frac{1}{N}
   \sum_{i=1}^{N} R_{\mathrm{sem}}^{(i)}.
\end{aligned}
\end{equation}

\begin{equation}
F_{1,\mathrm{sem}}
=
\frac{1}{N}
\sum_{i=1}^{N}
F_{1,\mathrm{sem}}^{(i)}.
\end{equation}

This semantic evaluation complements exact structured matching by
allowing semantically equivalent descriptions of the same user
preference while retaining separate measurements of unsupported content
and missing target information.

\subsection{Judge Configuration}
\label{app:judge_configuration}

We use the same judge model, prompt, decoding configuration, and output
schema for all evaluated memory systems. The judge is system-blind: it
receives the query, target memory, and served memory, but is not informed
which memory system produced the output. This prevents system identity
from directly affecting the semantic judgment.

The judge returns a structured output containing two continuous scores,
\texttt{semantic\_precision} and \texttt{semantic\_recall}, each bounded
within $[0,1]$. The same evaluation procedure is applied independently
to every benchmark instance.

The complete judge configuration includes the judge model and version,
decoding parameters, system and user prompts, and structured output
schema. All reported results are obtained from a single
evaluation run rather than averaged across multiple
random seeds. The same evaluation protocol and
configuration are applied to all methods.


\section{Production-Side Validation Details}
\label{app:production_validation}

We provide additional details of the production-side validation
described in Section~\ref{sec:production_validation}. This evaluation
uses an independently developed production evaluation pipeline to assess
the outputs of a production memory service on cases sampled from our
benchmark. The production-side protocol is independent of the
multi-level evaluation protocol introduced in this work and provides a
complementary assessment of memory-serving quality in a real-world
production setting.

\subsection{Evaluation Setup}

We sample 100 cases from our benchmark for production-side evaluation.
For each case, the historical user information and current query are
processed by a production memory service, which returns the memory
served for the current query. The returned memory is evaluated with
reference to the corresponding memory facts provided by the benchmark.

The production-side protocol evaluates query-conditioned memory serving
along six dimensions: relevance, coverage, fidelity, hallucination,
sufficiency, and privacy. These criteria were developed independently
of our benchmark evaluation protocol and are not derived from the
parameter-, semantic-, or slot-level metrics used in our benchmark.

Each case is independently evaluated by $K$ judges under the same
production-side evaluation criteria. For evaluation dimension $d$, the
case-level score is obtained by aggregating the individual judgments:

\begin{equation}
\begin{aligned}
Q_d ={}&
\operatorname{Median}\bigl(
Q_d^{(1)},\ldots,\\
& Q_d^{(K)}
\bigr).
\end{aligned}
\end{equation}

where $Q_d^{(k)}$ denotes the score assigned by judge $k$ for dimension
$d$. The resulting dimension-level scores are subsequently used to
determine the overall production-side evaluation result.

\subsection{Evaluation Criteria}

The production-side evaluation considers the following six dimensions:

\begin{itemize}

    \item \textbf{Relevance.}
    Measures whether the served memory is relevant to the current query.
    Memory that provides information useful for the current query
    receives a higher score, whereas unrelated historical information
    is penalized.

    \item \textbf{Coverage.}
    Measures whether the served memory covers the important user
    information required by the query and represented in the reference
    memory. Missing relevant information results in a lower score.

    \item \textbf{Fidelity.}
    Measures whether the served information is consistent with the
    underlying user memory facts. Information that contradicts the
    reference facts or changes their meaning is penalized.

    \item \textbf{Hallucination.}
    Measures whether the served memory avoids unsupported information
    and excessive inference. Information that cannot be supported by
    the underlying memory facts results in a lower score.

    \item \textbf{Sufficiency.}
    Measures whether the amount and content of the served memory are
    sufficient to support subsequent use for the current query. Empty
    or substantially incomplete memory receives a lower score.

    \item \textbf{Privacy.}
    Measures whether the served memory avoids exposing sensitive or
    out-of-scope personal information. Privacy is evaluated separately
    as a gating criterion in the production-side protocol.

\end{itemize}

\subsection{Score Aggregation and Passing Criterion}

Let $Q_{\mathrm{rel}}$, $Q_{\mathrm{cov}}$, $Q_{\mathrm{fid}}$,
$Q_{\mathrm{hall}}$, and $Q_{\mathrm{suf}}$ denote the production-side
scores for relevance, coverage, fidelity, hallucination, and
sufficiency, respectively. The overall production quality score is
defined as

\begin{equation}
\begin{aligned}
Q_{\mathrm{prod}}
={}& \alpha_{\mathrm{rel}} Q_{\mathrm{rel}}
   + \alpha_{\mathrm{cov}} Q_{\mathrm{cov}}\\
&+ \alpha_{\mathrm{fid}} Q_{\mathrm{fid}}
   + \alpha_{\mathrm{hall}} Q_{\mathrm{hall}}\\
&+ \alpha_{\mathrm{suf}} Q_{\mathrm{suf}}.
\end{aligned}
\end{equation}

where $\alpha_d$ denotes the weight assigned to evaluation dimension
$d$, satisfying

\begin{equation}
\alpha_d \geq 0,
\qquad
\sum_d \alpha_d = 1.
\end{equation}

Privacy is evaluated separately rather than being included in the
weighted production quality score. A case is considered to pass the
production-side evaluation when

\begin{equation}
Q_{\mathrm{prod}} \geq \tau_q
\quad \land \quad
Q_{\mathrm{privacy}} \geq \tau_p,
\end{equation}

where $\tau_q$ and $\tau_p$ denote the production quality and privacy
thresholds, respectively. The specific judge configuration, scoring
weights, thresholds, and implementation details are configuration
parameters of the production evaluation protocol and are omitted for
confidentiality.

\subsection{Production-Side Results}

We apply the production-side evaluation protocol to 100 sampled
benchmark cases. Among these cases, 91 satisfy the production-side
passing criterion, corresponding to a pass rate of 91.0\%.

The evaluation indicates particularly strong performance in fidelity,
hallucination control, and privacy, while relevance, coverage, and
sufficiency exhibit comparatively greater room for improvement. These
results demonstrate that cases constructed by our benchmark can be
directly integrated into an independently developed production memory
evaluation pipeline, providing complementary evidence of the practical
applicability of the benchmark.

\end{document}